\documentclass[letterpaper]{article} 
\usepackage[preprint]{aaai2027} 
\usepackage[hyphens]{url} 
\usepackage{graphicx} 
\usepackage{natbib} 
\usepackage{caption} 
\usepackage{amsmath,amssymb,amsthm}
\usepackage{booktabs}
\usepackage{array}
\usepackage{tabularx}
\usepackage{graphicx}
\usepackage{cutwin}
\usepackage{algorithm}
\usepackage{algpseudocode}
\newtheorem{theorem}{Theorem}
\newtheorem{lemma}{Lemma}
\newcolumntype{Y}{>{\raggedright\arraybackslash}X}

\newcommand{\cA}{\mathcal{A}}
\newcommand{\cO}{\mathcal{O}}

\newcommand{\Reg}{\mathrm{Reg}}
\newcommand{\unitclip}[1]{\left[#1\right]_{[0,1]}}
\newcommand{\algoname}{PhyloBandits}
\newcommand{\problemabbr}{CB-ADS}
\newcommand{\revfix}[1]{\textcolor{black}{#1}}

\title{\algoname: Contextual Bandits with Action-Dependent Support\\
for Evidence-Adaptive Phylogenetic Inference}

\author{
Yang Song\textsuperscript{1},
Lingfa Meng\textsuperscript{1},
Hao Wang\textsuperscript{2},
Samir Bhatt\textsuperscript{1,3},
Hengguan Huang\textsuperscript{1,3}\corresponding
}
\affiliations{
\textsuperscript{1}Section for Health Data Science and AI, Department of Public Health, University of Copenhagen, Denmark\\
\textsuperscript{2}School of Information Sciences, University of Illinois Urbana-Champaign, USA\\
\textsuperscript{3}MRC Centre for Global Infectious Disease Analysis, School of Public Health, Imperial College London, UK\\
hengguan.huang@sund.ku.dk
}

\begin{document}
\maketitle

\begin{abstract}
Many scientific systems must choose what evidence to acquire before making a
prediction.  Most contextual-bandit and tool-routing methods compare candidate
actions through a common task-level reward, which is insufficient when an action
changes what can be validly predicted.  In evidence-adaptive phylogenetics, an
inference route determines not only cost and accuracy, but also which evolutionary
claims are scientifically supportable.  We formalize this setting as
\emph{contextual bandits with action-dependent support} (\problemabbr) and
introduce \algoname{}, a cost-aware optimistic bandit method.  \algoname{}
factorizes route value into the fraction of target claims a route can support and
its accuracy on those claims.  Two uncertainty-aware heads estimate these factors
from observed case features and frozen language-model route priors, and an
optimistic exponent-product rule selects a feasible route under cost constraints.
\revfix{Under explicit optimism assumptions, we prove a conditional regret
bound for the same
exponent-product acquisition rule used by the implementation.}  On a GTDB r226
benchmark, \algoname{} \revfix{achieves the best Tree F1 and triplet
agreement among the compared methods in all three realized-cost strata}.
\problemabbr{} provides a general framework for adaptive evidence acquisition when
decisions change what can be validly claimed.
\end{abstract}

\section{Introduction}

Most phylogenetic methods assume that the evidence view and executor have already
been chosen: tree-building methods consume a specified alignment, placement
methods insert queries into a fixed reference tree, and taxonomy pipelines run a
predetermined marker--reference workflow
\citep{price2010fasttree,minh2020iqtree2,kozlov2019raxmlng,
barbera2019epang,balaban2020apples,chaumeil2020gtdbtk}.  Operational microbial
genomics often faces an earlier decision.  Given partial case information and a
requested claim scope, which evidence should be acquired, and which validated
executor should be run?  A case may be answerable with an SSU placement or may
require a genome-wide marker workflow
\citep{barbera2019epang,balaban2020apples,chaumeil2020gtdbtk}.  Escalating every
case wastes sequencing, compute, and turnaround time; stopping too early can
yield a plausible output whose resolution is not scientifically supported.

Tool-using language models can condition on task instructions and API
descriptions to propose actions or tool calls
\citep{yao2023react,schick2023toolformer,patil2024gorilla,qin2024toolllm}.
For scientific routing, however, a free-form plan does not by itself enforce
workflow eligibility, leakage guards, or resource constraints.  Conventional
contextual-bandit methods are also incomplete for this setting: linear and neural
UCB or Thompson-sampling methods compare actions through a scalar reward for a
shared task-level objective
\citep{li2010linucb,abbasi2011linear,zhou2020neuralucb,zhang2021neuralts}.
In evidence-adaptive phylogenetics, the selected route determines not only cost
and output quality, but also the subset of phylogenetic claims that can be
responsibly assessed.  This setting can be collapsed to a scalar reward, but
that reduction conflates two different outcomes---\emph{unsupported} claims and
\emph{supported but incorrect} claims---and discards the structured feedback
needed to decide whether richer evidence is useful.

\begin{figure*}[t]
\centering
\includegraphics[width=0.88\textwidth]{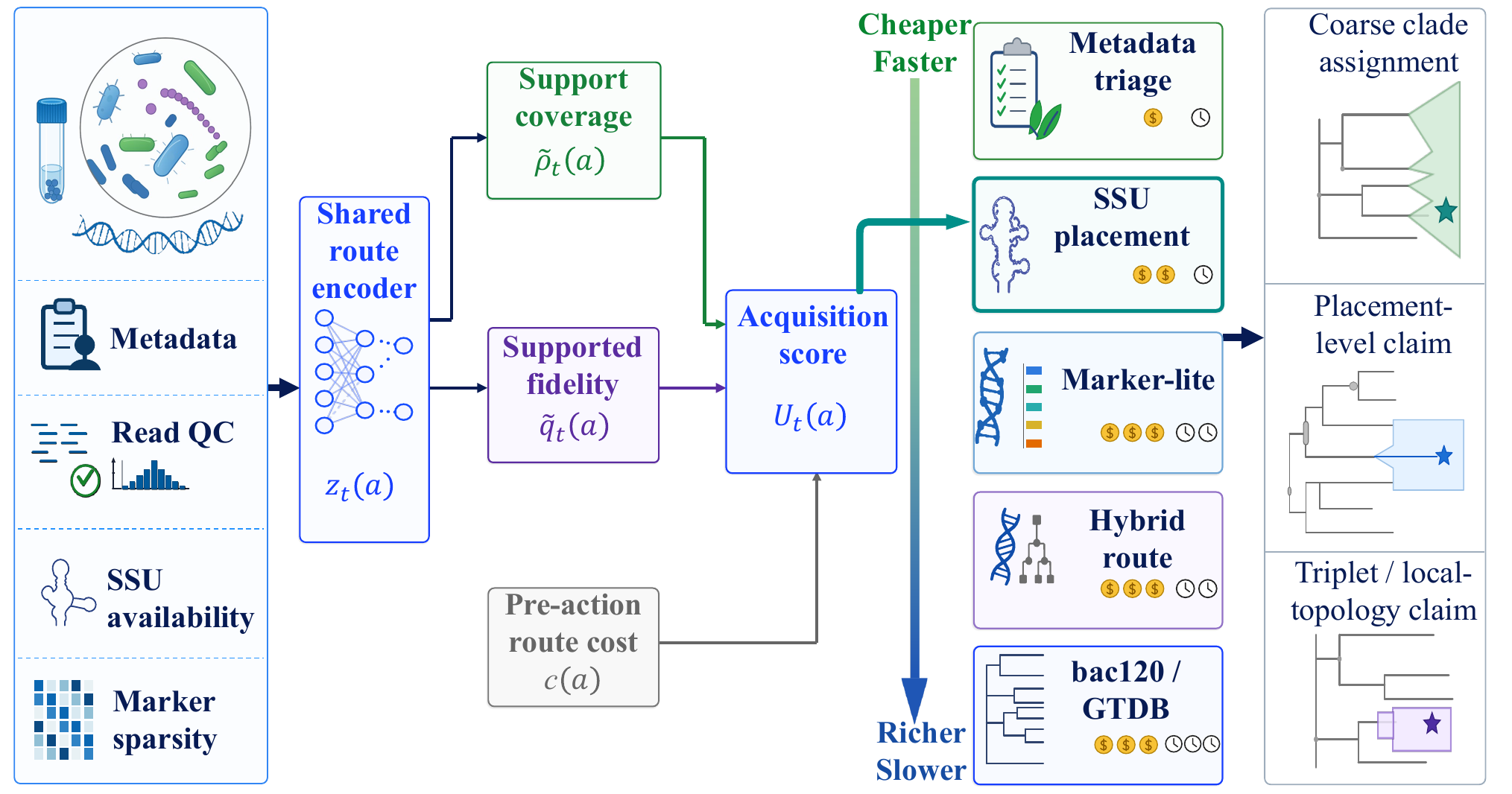}
\caption{Evidence-adaptive phylogenetic inference as action-dependent support.
The controller observes only pre-action case context, route cards, eligibility,
and cost, then selects one deterministic evidence--executor route.  The
action determines both the evidence acquired and the scope of phylogenetic claims
that the resulting output can support.}
\label{fig:overview}
\end{figure*}

We formalize this decision regime as \emph{contextual bandits with
action-dependent support} (\problemabbr).  Each route $a$ induces a support set
$S_t(a)$ over the target claim atoms for case $t$.  Route value therefore has two
statistically distinct factors: \emph{support coverage}, measuring how much of
the target claim space becomes answerable, and \emph{supported fidelity},
measuring accuracy within that supported region.  The distinction is not merely
diagnostic.  Exploration must account for uncertainty about whether evidence is
sufficient to support a claim at all, not only uncertainty about prediction
quality on a fixed target.

\algoname{} turns this principle into an auditable strategy layer above validated
phylogenetic workflows.  A frozen local language model converts task
instructions and route-card descriptions into cached semantic priors
\citep{yang2025qwen3}.  These priors are side information only: the final action
is selected by a reproducible bandit over deterministic routes, and the language
model never generates a tree.  Building on upper-confidence exploration in
stochastic, linear, and neural bandits
\citep{auer2002ucb,abbasi2011linear,zhou2020neuralucb}, the controller uses a
shared route-conditioned representation with two separate neural-linear UCB
heads, one for support coverage and one for support-conditioned fidelity.  It
combines their optimistic estimates through an exponent-product index and
subtracts an audited pre-action route cost after hard eligibility and budget
constraints have removed infeasible actions.

The resulting method isolates three questions that are otherwise entangled:
\emph{Can the route be executed?  What claim scope can it support?  Is the
expected gain in supported fidelity worth its cost?}  We analyze the
implemented exponent-product acquisition rule \revfix{under the last-layer
optimism assumptions stated in Theorem~\ref{thm:exponent}.}  Empirically, the
factorized controller \revfix{achieves the best Tree F1 and triplet agreement
across the three realized-cost regimes of our benchmark}.

Our contributions are:
\begin{itemize}
    \item We introduce \problemabbr, a contextual-bandit formulation in which
    each action changes the support on which downstream scientific fidelity is
    defined.
    \item We propose \algoname{}, an LLM-conditioned but bandit-controlled
    evidence router with separate optimistic models for support coverage and
    supported fidelity, hard route contracts, and cost-aware exponent-product
    acquisition.  \revfix{We establish a conditional regret bound, under the stated
    optimism assumptions, for arbitrary positive exponents.}
    \item We evaluate the method on an auditable GTDB r226 benchmark
    \citep{parks2026gtdb} against
    fixed phylogenetic workflows, supervised routers, scalar neural bandits, and
    LLM tool-routing baselines.  \algoname{} obtains the best Tree F1 and triplet
    agreement in all three realized-cost strata.
\end{itemize}

\section{Related Work}

\subsection{Bandits under resource, feedback, and coverage constraints.}
Upper-confidence and posterior-sampling methods balance exploration and
exploitation in stochastic, linear, and neural contextual bandits
\citep{auer2002ucb,li2010linucb,abbasi2011linear,zhou2020neuralucb,
zhang2021neuralts,kassraie2022neural}.  Resource-constrained contextual bandits
optimize reward subject to consumable budgets or linear packing/covering
constraints
\citep{badanidiyuru2014resourceful,agrawal2016cbwk,slivkins2023constraints}.
Other formulations make context or reward feedback costly, while partial
monitoring lets the chosen action determine the signal observed by the learner
\citep{gan2024budgeted,tucker2023costly,bartok2014partial}.  Selective
classification instead trades prediction coverage, or hierarchical specificity,
against risk \citep{geifman2017selective,goren2024hierarchical}.  These lines
capture individual ingredients of our setting, but not their coupling:
resource-constrained bandits retain a common scalar utility, partial monitoring
changes feedback rather than the scientific scope of the output, and selective
prediction varies abstention or specificity within a task-defined label space.
In \problemabbr{}, every evidence route induces a claim-level support mask and
fidelity is learned only on that mask.  Although one may collapse the outcome to
supported-correct mass, doing so discards the two supervision signals and their
distinct uncertainties, which \algoname{} explicitly exploits.

\subsection{Per-instance algorithm, model, and phylogenetic workflow routing.}
Per-instance algorithm selection maps instance features to a member of a fixed
solver portfolio, typically optimizing runtime or task performance
\citep{rice1976algorithm,xu2008satzilla,lindauer2015autofolio}.  LLM tool-use
agents generate action traces or API calls
\citep{yao2023react,schick2023toolformer,patil2024gorilla,qin2024toolllm},
whereas model routers and cascades select among language models using quality,
preference, and cost signals
\citep{chen2024frugalgpt,shnitzer2024llmrouter,ong2025routellm}.  Phylogenetic
executors solve reconstruction, placement, or taxonomy assignment after the
alignment, reference, and evidence view have been specified
\citep{price2010fasttree,minh2020iqtree2,kozlov2019raxmlng,
barbera2019epang,balaban2020apples,balaban2022apples2,
turakhia2021usher,chaumeil2020gtdbtk}.  \algoname{} is complementary to these
lines: its action set is a finite portfolio of validated evidence--executor
routes, but eligibility is enforced before ranking, selection is
uncertainty-aware, and the chosen route changes the supportable claim set.  The
language model contributes frozen semantic side information; the bandit, rather
than a generated plan, controls the scientific decision.  Thus the contribution
is not a new tree-search backend or a generic LLM router, but a structured online
objective and learning rule for evidence routes with action-dependent support.

\section{Problem Formulation}
\label{sec:problem}

We tackle \emph{evidence-adaptive phylogenetic routing}.  At round $t$, the
learner observes pre-action context $c_t=(x_t,b_t,I_t,E_t)$, where $x_t$ is the
vector of pre-action numeric case features, $b_t$ records resource and modality
constraints, $I_t$ specifies the requested claim, and $E_t$ is a short
pre-action evidence summary.  The learner also receives route cards
$\{D_a\}_{a\in\cA}$.  Concrete context--route-card examples appear in
Appendix Section~B.5.  Eligibility rules and hard resource caps define
the feasible set $\cA_t\subseteq\cA$.  The learner outputs one route
$a_t\in\cA_t$; its deterministic executor returns a phylogenetic result
$\widehat y_t(a_t)$ and a support set $S_t(a_t)\subseteq\cO_t$ over the
requested claim atoms.  The key difficulty is that the action determines both
the prediction and which target claims can be validly evaluated.  If
$f_t(\omega,a)\in[0,1]$ is correctness on a supported claim $\omega$,
$C_t(a)\in[0,1]$ is its normalized pre-action cost, and $\lambda\ge 0$ is the
cost trade-off, the per-route utility is
\begin{equation}
 u_t(a)=\frac{1}{|\cO_t|}\sum_{\omega\in S_t(a)}f_t(\omega,a)
 -\lambda C_t(a)
\label{eq:problem-objective}
\end{equation}
subject to $a\in\cA_t$.  Thus, unlike a standard contextual bandit, an
unsupported claim is not equivalent to an incorrect one.  Gold topology, oracle
routes, and post-action quality metrics are never available when $a_t$ is
selected.

\section{\algoname{}}
\label{sec:method}

\problemabbr{} creates three interdependent design requirements: the
router must (i) exploit semantic route descriptions without handing scientific control to a free-form
language model, (ii) distinguish uncertainty in support from uncertainty in fidelity,
and (iii) respect hard eligibility together with audited resource costs. Figure~\ref{fig:overview} summarizes the overall \algoname{} framework. \algoname{}
addresses these requirements with a pre-action only route encoder, two factorized
neural-linear UCB heads, and a cost-aware acquisition rule, inspired by
linear and neural UCB exploration
\citep{abbasi2011linear,zhou2020neuralucb}.

The encoder combines numeric case features with task instructions and route-card
semantics.  The two estimators use separate labels, covariance matrices, and
confidence widths for support coverage and fidelity conditional on support.  The
acquisition rule combines their optimistic estimates with pre-action route cost.
Hard eligibility and resource caps are enforced before ranking, so an unavailable
or over-budget route can never be rescued by a high learned score.  The language
model supplies frozen semantic side information, the bandit controls exploration
and selection, and a deterministic executor produces the phylogenetic output.

\textbf{Notation and information boundary.}
Throughout this section, $t$ indexes routing rounds, $a$ indexes routes, and
$j\in\{\rho,q\}$ indexes the coverage or fidelity head.  The context
components $(x_t,b_t,I_t,E_t)$, route card $D_a$, feasible set $\cA_t$, support
set $S_t(a)$, claim set $\cO_t$, correctness score $f_t(\omega,a)$, and
normalized cost $C_t(a)$ retain the definitions introduced in the Problem
Formulation section.
All context, card, eligibility, and cost variables are available before selection;
$S_t(a_t)$ and its coverage/fidelity labels are observed only after the chosen
route executes.  \revfix{To distinguish reporting from acquisition, let
$c_t(a)\in[0,1]$ denote the raw ledger cost reported in the experiments and let
$C_t(a)=c_t(a)/B_t$ denote the cap-normalized cost used by the acquisition rule
under active cap $B_t$.}

\subsection{Factorizing action-dependent support}

A single scalar route reward conflates two qualitatively different failures: a
route may cover too little of the requested claim space, or it may be inaccurate
within the region it can support.  We therefore model coverage and conditional
fidelity separately, preserving the scientific meaning of unsupported outcomes
and exposing which source of uncertainty richer evidence can resolve.

Formally, let $m_t=|\cO_t|$ be the number of requested claim atoms and
write $u\vee v=\max\{u,v\}$.  The first term in
Eq.~\eqref{eq:problem-objective} factorizes as
\begin{equation}
\rho_t(a)=\frac{|S_t(a)|}{m_t},
\qquad
q_t(a)=\frac{1}{|S_t(a)|\vee 1}
\sum_{\omega\in S_t(a)} f_t(\omega,a).
\label{eq:factors}
\end{equation}
Here $\rho_t(a)\in[0,1]$ is \emph{support coverage}, $q_t(a)\in[0,1]$ is
\emph{support-conditioned fidelity}, and
$M_t(a)=\rho_t(a)q_t(a)$ is the fraction of all $m_t$ target atoms that are both
supported and correct.  The indicator of nonempty support is
$\eta_t(a)=\mathbf 1\{|S_t(a)|>0\}$; the fidelity label is masked when
$\eta_t(a)=0$, so that an unsupported route is not learned as an inaccurate one.

Let
$\bar\rho_t(a)=\mathbb E[\rho_t(a)\mid c_t,D_a]$ and
$\bar q_t(a)=\mathbb E[q_t(a)\mid c_t,D_a,\eta_t(a)=1]$ denote the conditional
factor means under observed pre-action information, with $\bar q_t(a)=0$ when the
route has no support.  For positive coverage and fidelity exponents
$p_\rho,p_q>0$ and cost weight $\lambda\ge0$, the operating utility is
\begin{equation}
\mu_t^{(p)}(a)=
\bar\rho_t(a)^{p_\rho}\bar q_t(a)^{p_q}-\lambda C_t(a),
\label{eq:utility}
\end{equation}
where the superscript $(p)$ denotes the exponent pair $(p_\rho,p_q)$.
\revfix{At $p_\rho=p_q=1$, Eq.~\eqref{eq:utility} is the conditional-mean
surrogate used by the router.  It equals the conditional expectation of the
realized objective in Eq.~\eqref{eq:problem-objective} only under the
factorized-mean condition
$\mathbb E[\rho_t(a)q_t(a)\mid c_t,D_a]=\bar\rho_t(a)\bar q_t(a)$; we do not
identify these quantities without that condition.}  The exponents expose
different coverage--fidelity operating points without changing either learning
target.  If all routes share the same
support set, $\rho_t(a)$ is constant and the problem reduces to an ordinary
cost-sensitive contextual bandit; the new regime arises because the action
changes what can be supported.

\subsection{LLM-conditioned route representation}

Pre-action numeric diagnostics reveal which evidence is available, but they do not
fully express whether a route's declared capabilities match the requested claim.
We therefore convert task instructions and route cards into frozen semantic side
information, improving transfer across cases and routes without delegating the
scientific decision to unconstrained language-model generation.

Let $D_a$ be the natural-language card for route $a$, describing its evidence
modality, executor, eligibility, claim scope, cost tier, and leakage guard.  A
frozen Qwen3-14B model reads $(I_t,E_t,D_a)$ and produces a cached pre-action only
prior tuple
\[
\pi_t(a)=\bigl(\pi_t^\rho(a),\pi_t^q(a),\kappa_t(a),r_t(a)\bigr),
\]
where $\pi_t^\rho$ and $\pi_t^q$ are semantic priors for coverage and fidelity,
$\kappa_t$ is a confidence feature, and $r_t$ is a route-rank feature
\citep{yang2025qwen3}.  These values are neither outcome labels nor additive
bonuses in the acquisition score; they are frozen side information shared by the
two estimators.

The resulting route-conditioned representation is
\begin{equation}
\begin{aligned}
z_t(a)=\phi_\theta\bigl([&x_t,b_t,e_a,C_t(a),\pi_t^\rho(a),\pi_t^q(a),\\
&\kappa_t(a),r_t(a),x_t\otimes e_a]\bigr)\in\mathbb R^d.
\end{aligned}
\label{eq:representation}
\end{equation}
Here $\phi_\theta$ is the shared feature encoder with parameters $\theta$ and
output dimension $d$; brackets denote feature concatenation; $e_a$ is the
route-and-active-cap encoding; and $x_t\otimes e_a$ denotes optional
route-by-numeric interaction features.  A strict feature whitelist admits only
pre-action columns and removes identifiers or fields associated with gold topology,
hidden taxonomy, oracle actions, triplet scores, nRF, or other post-action
outcomes.

\subsection{Factorized neural-linear optimism}

Point estimates alone can prematurely commit to routes favored by the warm start.
Upper-confidence-bound algorithms instead add a confidence bonus to the estimated
reward to encourage optimistic exploration
\citep{auer2002ucb,abbasi2011linear,zhou2020neuralucb}, but one scalar UCB still
cannot reveal whether uncertainty concerns support or fidelity.  We therefore use
separate neural-linear UCB heads, which preserve factor-specific uncertainty and
allow the fidelity model to update only when the selected route supports at least
one claim.

The two post-action feedback targets are
\[
y_t^\rho(a)=\rho_t(a),\qquad
y_t^q(a)=\frac{1}{|S_t(a)|\vee1}
\sum_{\omega\in S_t(a)}f_t(\omega,a),
\]
where $y_t^q(a)$ is used only when $\eta_t(a)=1$.  For compactness, let
$z_s=z_s(a_s)$, $y_s^j=y_s^j(a_s)$, and $\eta_s=\eta_s(a_s)$ for the route
$a_s$ selected on an earlier online round $s<t$.  Let $\lambda_0>0$ be the
ridge parameter and $I_d$ the $d\times d$ identity matrix.  The initial states
$(V_{j,1},g_{j,1})$ contain the route-complete offline warm start; without such
data they equal $(\lambda_0 I_d,0)$.  Before online round $t$,
\begin{align}
V_{\rho,t}&=V_{\rho,1}+\sum_{1\le s<t}z_s z_s^\top,
& g_{\rho,t}&=g_{\rho,1}+\sum_{1\le s<t}z_s y_s^\rho,\\
V_{q,t}&=V_{q,1}+\sum_{1\le s<t}\eta_s z_s z_s^\top,
& g_{q,t}&=g_{q,1}+\sum_{1\le s<t}\eta_s z_s y_s^q.
\label{eq:ridge}
\end{align}
Thus $V_{j,t}\in\mathbb R^{d\times d}$ is the regularized design matrix and
$g_{j,t}\in\mathbb R^d$ is the response-weighted feature vector for head
$j\in\{\rho,q\}$.  Online replay adds only the selected route.

The ridge coefficient and mean prediction are
$\widehat\theta_{j,t}=V_{j,t}^{-1}g_{j,t}$ and
$\widehat j_t(a)=z_t(a)^\top\widehat\theta_{j,t}$, respectively.  Define the
elliptical uncertainty scale
$s_{j,t}(a)=\|z_t(a)\|_{V_{j,t}^{-1}}
=(z_t(a)^\top V_{j,t}^{-1}z_t(a))^{1/2}$ and let $\beta_j\ge0$ be the calibrated
exploration multiplier for head $j$.  The optimistic factor is
\begin{equation}
\widetilde j_t(a)=
\unitclip{\widehat j_t(a)+\beta_j s_{j,t}(a)},
\qquad j\in\{\rho,q\},
\label{eq:ucbheads}
\end{equation}
where $[v]_{[0,1]}=\min\{1,\max\{0,v\}\}$ clips a scalar to the valid target
range.  Accordingly, $\widetilde\rho_t(a)$ and $\widetilde q_t(a)$ are separate
upper-confidence estimates of support coverage and supported fidelity.

The scalar NeuralUCB baseline \citep{zhou2020neuralucb} instead models a single route-level reward with a single UCB uncertainty estimate, rather than separately modeling uncertainty in support and conditional fidelity.

\subsection{Cost-aware exponent-product acquisition}

Accurate factor estimates do not by themselves define a deployment policy,
because different resource regimes value expanded support and improved fidelity
differently.  We therefore combine the two optimistic factors with audited
pre-action cost in a tunable exponent-product index, while hard feasibility
filtering guarantees that invalid or over-budget routes cannot be selected.

For every feasible route, \algoname{} computes
\begin{equation}
\begin{aligned}
U_t(a)&=\widetilde\rho_t(a)^{p_\rho}
\widetilde q_t(a)^{p_q}-\lambda C_t(a),\\
a_t&\in\arg\max_{a\in\cA_t}U_t(a).
\end{aligned}
\label{eq:score}
\end{equation}
where $U_t(a)$ is the acquisition score and $a_t$ is the selected feasible
route; infeasible routes receive score $-\infty$.  The exponents reshape the
operating preference without redefining either supervised target:
$0<p_\rho<1$ compresses
ratios among nonzero coverage values, while larger $p_q$ emphasizes
high-fidelity routes.  The factors are clipped before exponentiation, and the
LLM priors affect selection only through $z_t(a)$.

The modules must be composed without crossing the pre-action information
boundary: eligibility, semantic priors, uncertainty, and cost (Appendix
Section~C.1) are available before selection, whereas support and fidelity
labels arrive only after the chosen route executes.  Appendix Algorithm~S1
gives the complete warm-start, selection, and masked-update pseudocode.  It
initializes both ridge heads from the route-complete offline ledger, then
executes only the selected route online: coverage is updated on every round,
while fidelity is updated only when the route supports at least one claim atom.
This preserves bandit feedback and prevents counterfactual leakage.

\subsection{Regret for arbitrary positive exponents}

A flexible acquisition rule is useful only if its exploration cost can be
controlled rather than justified heuristically.  We therefore analyze the same
positive exponents used by the policy, showing that each factor pays only for
its own uncertainty and that the fidelity contribution is suppressed when the
selected route has no support.

The analysis matches the deployed exponentiated acquisition over a horizon of
$T$ routing rounds.  For $j=\rho$ set $p_j=p_\rho$ and
$\bar j_t(a)=\bar\rho_t(a)$; for $j=q$ set $p_j=p_q$ and
$\bar j_t(a)=\bar q_t(a)$.  Define the power-continuity constants
$\kappa_j=\min\{1,p_j\}$ and $L_j=\max\{1,p_j\}$, and reuse the uncertainty scale
$s_{j,t}(a)=\|z_t(a)\|_{V_{j,t}^{-1}}$ from Eq.~\eqref{eq:ucbheads}.  Let
$a_t^\star\in\arg\max_{a\in\cA_t}\mu_t^{(p)}(a)$ be the best feasible route
under the same operating utility and define cumulative regret
\[
\Reg_p(T)=\sum_{t=1}^T
\bigl[\mu_t^{(p)}(a_t^\star)-\mu_t^{(p)}(a_t)\bigr].
\]
Coverage is observed on every round, whereas fidelity is updated only on rounds
with nonempty selected support.  Accordingly, let
$\mathcal I_\rho=\{1,\ldots,T\}$,
$\mathcal I_q=\{t:\eta_t(a_t)=1\}$, and $T_j=|\mathcal I_j|$.  Finally,
\[
\Gamma_{j,T_j}=\log\frac{\det(V_{j,T+1})}{\det(V_{j,1})}
\]
is the log-determinant growth of head $j$ over its $T_j$ online update rounds;
$V_{j,1}$ includes any offline warm start.

\begin{theorem}[Exponent-product regret]
\label{thm:exponent}
Assume $s_{j,t}(a)\le1$ and the clipped UCBs are optimistic with
$0\le\widetilde j_t(a)-\bar j_t(a)\le2\beta_j s_{j,t}(a)$ for every
$j\in\{\rho,q\}$ and feasible route $a$.  \revfix{Assume additionally that
support nonemptiness is deterministic for a fixed case--route pair, so
$\eta_t(a)=1$ if and only if $\bar\rho_t(a)>0$; this matches the deterministic
route executors used in the benchmark.}  Assume also that the pre-action
cost used in the index is the cost defining regret.  Then the selected route has
instantaneous regret at most
\[
L_\rho(2\beta_\rho s_{\rho,t}(a_t))^{\kappa_\rho}
+\bar\rho_t(a_t)^{p_\rho}
L_q(2\beta_q s_{q,t}(a_t))^{\kappa_q}.
\]
If
$\sum_{t\in\mathcal I_j}s_{j,t}(a_t)^2\le2\Gamma_{j,T_j}$ for each head,
then on the same simultaneous optimism event,
\[
\Reg_p(T)\le
\sum_{j\in\{\rho,q\}}
L_j(2\beta_j)^{\kappa_j}
T_j^{1-\kappa_j/2}(2\Gamma_{j,T_j})^{\kappa_j/2}.
\]
\end{theorem}

The proof combines the H\"older continuity of $u\mapsto u^p$ on $[0,1]$ with
an elliptical-potential argument on each head's observed subsequence
\citep{abbasi2011linear}.  The
$\bar\rho^{p_\rho}$ factor suppresses fidelity error when the selected route has
empty support.  Under the standard condition
$\beta_j^2\Gamma_{j,T_j}=o(T_j)$, the regret is sublinear for every fixed
positive exponent, although very small exponents yield correspondingly weaker
rates.  The supplement gives the complete proof together with representation-
and cost-error terms.

\begin{figure}[t!]
\centering
\includegraphics[width=\columnwidth]{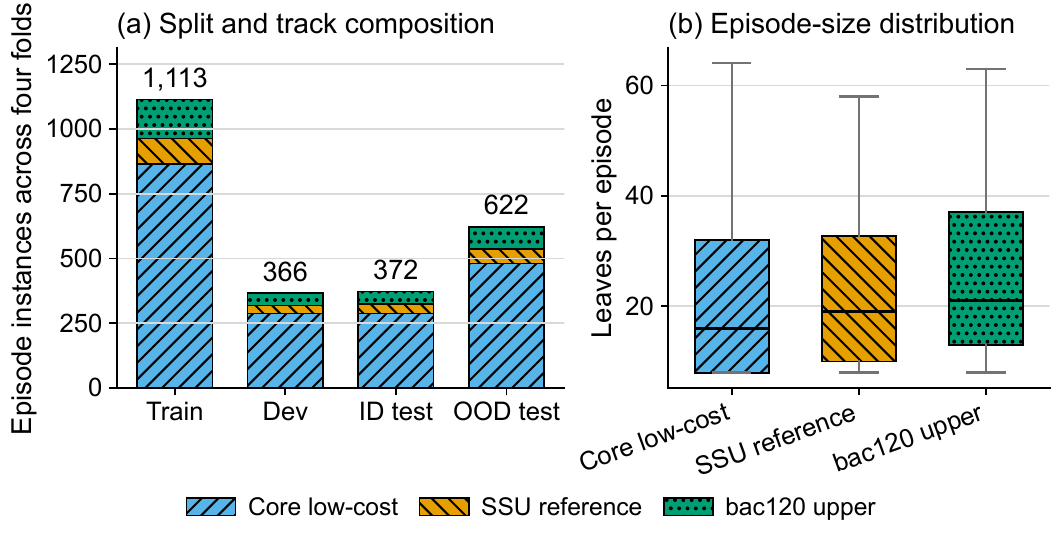}
\caption{Dataset composition from the public fold indices.
\textbf{Left:} route episodes by split and evidence group.
\textbf{Right:} episode leaf-count distributions by split and evidence group.}
\label{fig:dataset-statistics}
\end{figure}

\section{Evidence-Adaptive Phylogenetic Instantiation}
\label{sec:instantiation}

A route is a reproducible evidence--executor bundle, not a free-form plan.
Each route card fixes the required input view, deterministic executor, quality
filters, fallback behavior, claim scope, support-mask rule, and normalized
ledger cost.  This contract lets the controller use semantic route descriptions
while keeping the scientific computation inspectable and replayable.

The complete audited inventory, including pre-action evidence, deterministic
executors, supported outputs, and cost tiers, is reported in
\textbf{Appendix Table S1}.

\textbf{Claim atoms and support masks.}
We instantiate $\cO_t$ as rooted triplets over a fixed split-local panel.
A route supports a triplet only when the required leaves survive its evidence
and quality filters and the executor resolves the relevant relation.  Supported
relations contribute a binary or fractional correctness score to $q$; unsupported
atoms affect $\rho$ but do not generate a fidelity label.  This makes two kinds
of failure distinguishable: a cheap route can be extremely accurate on a small,
coarse subset, while a richer route can cover more atoms yet still make some
supported errors.

\textbf{Pre-action only LLM conditioning.}
Route-card prompts contain only requested claim scope, pre-action evidence
availability, quality summaries, eligibility rules, and cost tier.  Cached
Qwen3 features are computed once and never updated from benchmark outcomes.
They serve as representation inputs to both heads; the decision rule remains the
bandit index in Eq.~\eqref{eq:score}.  This cleanly separates the effect of
semantic side information from the effect of exploration and from the effect of
warm-start initialization.

\begin{table}[t!]
\centering
\footnotesize
\setlength{\tabcolsep}{1.4pt}
\renewcommand{\arraystretch}{0.86}

\begin{tabularx}{\columnwidth}{@{}>{\raggedright\arraybackslash}Xrrrr@{}}
\toprule
Method & F1 $\uparrow$ & nRF $\downarrow$ & Trip. $\uparrow$ & Cost $\downarrow$ \\
\midrule

\multicolumn{5}{@{}l}{\emph{Low: $C\le0.25$}}\\[-1pt]
Fixed Priority & 0.107 & 0.893 & 0.429 & 0.200\\
Gradient-Boosted Classifier & 0.086 & 0.824 & 0.438 & 0.140\\
Marker-Lite NJ & 0.120 & 0.880 & 0.434 & 0.250\\
Metadata NJ & 0.097 & 0.903 & 0.418 & \textbf{0.050}\\
Zero-Shot LLM & 0.107 & 0.846 & 0.426 & 0.193\\
ReAct & 0.105 & 0.862 & 0.430 & 0.200\\
SSU NJ & 0.057 & \textbf{0.709} & 0.414 & 0.150\\
Scalar Neural-Linear UCB & 0.096 & 0.820 & 0.433 & 0.153\\
Toolformer--Gorilla & 0.074 & 0.781 & 0.427 & 0.166\\
\textbf{\algoname{} (ours)} & \textbf{0.122} & 0.804 & \textbf{0.444} & 0.198\\

\midrule
\multicolumn{5}{@{}l}{\emph{Mid: $0.25<C\le0.55$}}\\[-1pt]
APPLES-2 & 0.195 & 0.640 & 0.564 & 0.540\\
EPA-ng & 0.181 & 0.655 & 0.560 & 0.540\\
FastTree 2 (SSU) & 0.247 & 0.602 & 0.556 & \textbf{0.344}\\
Fixed Priority & 0.093 & 0.907 & 0.424 & 0.350\\
Gradient-Boosted Classifier & 0.185 & 0.706 & 0.555 & 0.424\\
Zero-Shot LLM & 0.211 & 0.652 & 0.574 & 0.517\\
ReAct & 0.188 & 0.659 & 0.562 & 0.541\\
Scalar Neural-Linear UCB & 0.216 & 0.682 & 0.572 & 0.430\\
Toolformer--Gorilla & 0.223 & 0.761 & 0.523 & 0.429\\
\textbf{\algoname{} (ours)} & \textbf{0.294} & \textbf{0.589} & \textbf{0.594} & 0.447\\

\midrule
\multicolumn{5}{@{}l}{\emph{High: $0.55<C\le1$}}\\[-1pt]
FastTree 2 (bac120) & 0.605 & 0.310 & 0.765 & 0.739\\
IQ-TREE 2 (bac120) & 0.604 & 0.311 & 0.765 & 0.739\\
RAxML-NG (bac120) & 0.605 & 0.311 & 0.766 & 0.739\\
Fixed Priority & 0.599 & 0.318 & 0.763 & 0.851\\
Gradient-Boosted Classifier & 0.482 & 0.393 & 0.684 & 0.606\\
Pre-action Prior Ranking & 0.404 & 0.538 & 0.637 & \textbf{0.603}\\
Zero-Shot LLM & 0.599 & 0.328 & 0.762 & 0.841\\
ReAct & 0.482 & 0.471 & 0.687 & 0.627\\
Scalar Neural-Linear UCB & 0.610 & 0.355 & 0.765 & 0.731\\
Toolformer--Gorilla & 0.606 & 0.325 & 0.761 & 0.857\\
\textbf{\algoname{} (ours)} & \textbf{0.633} & \textbf{0.307} & \textbf{0.779} & 0.816\\

\bottomrule
\end{tabularx}

\caption{Main quality--cost comparison. Values are rounded to three decimal
places; all analyses use the unrounded values. Bold marks the best value within
each cost stratum.}
\label{tab:main}
\end{table}

\subsection{Benchmark construction}
\label{sec:benchmark}

We derive the benchmark from immutable GTDB release r226 resources
\citep{parks2026gtdb}. The released construction
contains four pairwise leaf-disjoint reference subtrees. Each subtree supplies
30 sampled leaf-set templates with target sizes 8, 16, 32, and 64; each
template is materialized into route-appropriate evidence tracks. Across the
four leave-one-subtree-out folds, this gives 480 fold-template instances and
2,473 template-track episodes. Core low-cost tracks exist for every template;
SSU-reference and bac120 tracks appear only when eligible.
Figure~\ref{fig:dataset-statistics} summarizes the split composition.

Within a fold, the held-out subtree provides OOD evaluation while the remaining
three contribute disjoint train, development, and ID pools.  The reported
comparison aggregates, per fold, 18 ID and 30 OOD template instances.

The construction is deterministic from release-pinned files. Split-local
identifiers replace biological names in router-visible payloads, and a strict
feature whitelist excludes taxonomy strings, subtree and fold identifiers,
gold trees, executor outputs, oracle actions, and all post-action metrics.
Gold artifacts remain available only to the scorer and auditor, not to the
router.

\subsection{Evaluation protocol and baselines}

We group complete configurations by \revfix{mean realized raw ledger cost
$\bar c$: Low ($\bar c\le 0.25$), Mid ($0.25<\bar c\le 0.55$), and High
($0.55<\bar c\le 1$).}  These are realized-cost strata, not identical source
action spaces; the supplement records the underlying source caps.  \revfix{The
$C$ in Table~\ref{tab:main} denotes the mean realized raw ledger cost $\bar c$,
whereas $C_t(a)$ in Eq.~\eqref{eq:score} denotes cap-normalized route cost.}
Cost is a
predeclared benchmark ledger, not a claim about laboratory pricing or hardware
billing.

The main paper reports three tree metrics together with cost.  After pruning the
prediction and reference to their common leaves, Tree F1 compares
\revfix{nontrivial rooted-cluster sets}, normalized Robinson--Foulds distance
(nRF) measures \revfix{rooted-cluster symmetric difference}, and triplet
agreement averages the correctly resolved closest-pair relation over comparable
rooted triplets
\citep{robinson1981comparison,critchlow1996triples}.  Coverage, conditional
fidelity, support mass, and invalid-route diagnostics are still recorded and are
used in the operating-point analyses.  \revfix{Because the three tree metrics
are computed after common-leaf pruning, they must be interpreted jointly with
support diagnostics; unsupported leaves are not counted as topology errors in
those metrics.}

Baselines include fixed workflows and published phylogenetic executors
(neighbor joining, UPGMA, FastTree 2, IQ-TREE 2, RAxML-NG, EPA-ng, and
APPLES-2) \citep{saitou1987neighbor,sokal1958upgma,price2010fasttree,
minh2020iqtree2,kozlov2019raxmlng,barbera2019epang,balaban2022apples2}; routing
controls (Fixed Priority, a gradient-boosted classifier, Pre-action Prior Ranking,
and Scalar Neural-Linear UCB) \citep{friedman2001gradient,pedregosa2011scikit,
abbasi2011linear,zhou2020neuralucb}; and pre-action only LLM selectors using the
same local Qwen3-14B checkpoint and deterministic decoding for Zero-Shot,
ReAct, and \revfix{Toolformer--Gorilla-style} prompting
\citep{yang2025qwen3,yao2023react,schick2023toolformer,patil2024gorilla}.  All
methods operate over the same route library and receive no gold or post-action
features.

\subsection{Evaluation questions}

We organize the experiments around four questions.
\textbf{(H1)} \revfix{Within a common realized-cost stratum}, does modeling
support separately from fidelity improve downstream tree quality?  \textbf{(H2)} Are the gains explained
by better navigation of the quality--cost trade-off rather than simply by
spending more?  \textbf{(H3)} Are coverage and conditional-fidelity estimates
separately auditable, and does their factorization improve cumulative realized
utility over a scalar neural-linear UCB on the same ordered Mid-budget sequence?
\textbf{(H4)} \revfix{How do factorization, separate uncertainty estimates,
pre-action priors, and warm starts affect the final controller in a cumulative
ablation?}

\section{Results}
\label{sec:results}

Table~\ref{tab:main} directly answers \textbf{H1}.  At low cost,
\algoname{} has the best Tree F1 (0.122) and the best triplet agreement
(0.444) while remaining in the same cost regime as the other low-cost
controllers.  The only low-budget metric it does not win is nRF, where SSU NJ
benefits from its narrower operating profile.  At mid cost, the factorized
controller is best on all three tree metrics, improving Tree F1 over FastTree 2
(SSU) by 0.0468 while using a moderate mean cost of 0.447.  At high cost,
\algoname{} \revfix{outperforms the listed bac120 and LLM routing
baselines on the reported common-leaf metrics}, reaching 0.633 Tree F1, 0.307
nRF, and 0.779 triplet agreement.

Appendix Fig.~S1 and its accompanying discussion provide the quality--cost
operating-point analysis for \textbf{H2}.

\subsection{Direct diagnostics of factorization}
\label{sec:factorization-diagnostics}

\begin{figure}[t]
\centering

\includegraphics[
  width=0.94\columnwidth
]{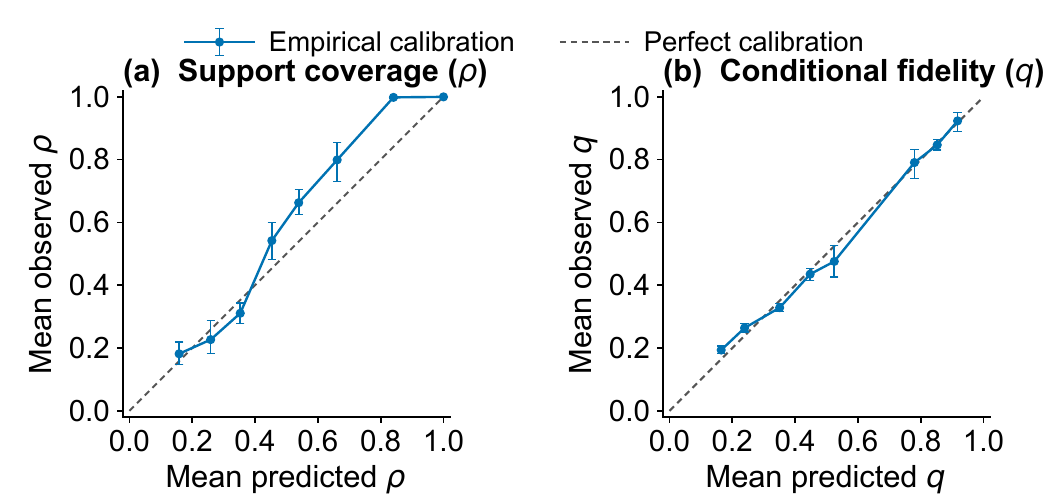}

\includegraphics[
  width=0.94\columnwidth
]{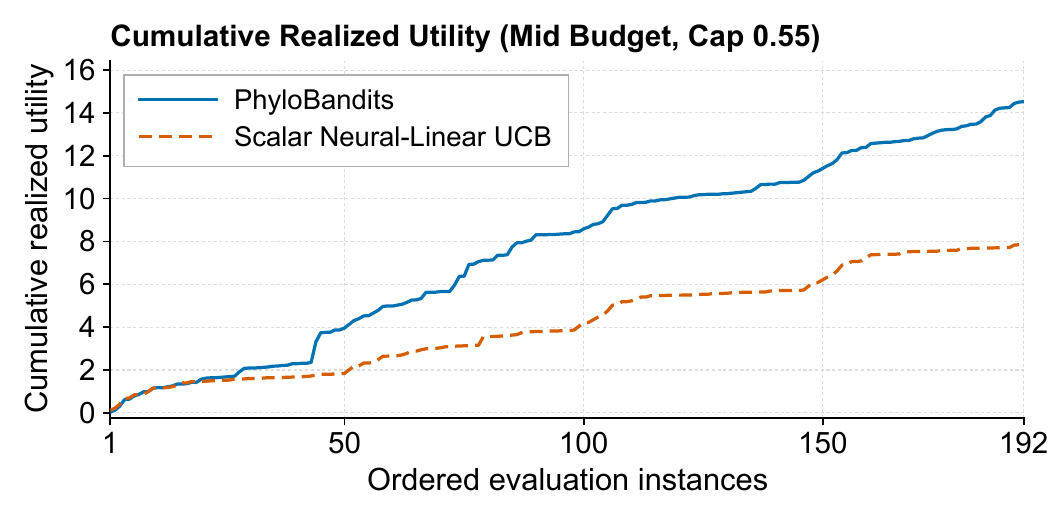}

\caption{Direct diagnostics of the factorized design in the Mid-budget
regime. \textbf{Top:} Adaptive eight-bin reliability diagrams for support
coverage $\rho$ and conditional fidelity $q$.
\textbf{Bottom:} Cumulative realized utility over the same 192 ordered
instances at cap $0.55$, comparing \algoname{} with Scalar Neural-Linear UCB.}
\label{fig:factorization-diagnostics}
\end{figure}

\begin{figure}[t]
\centering
\includegraphics[width=\columnwidth]{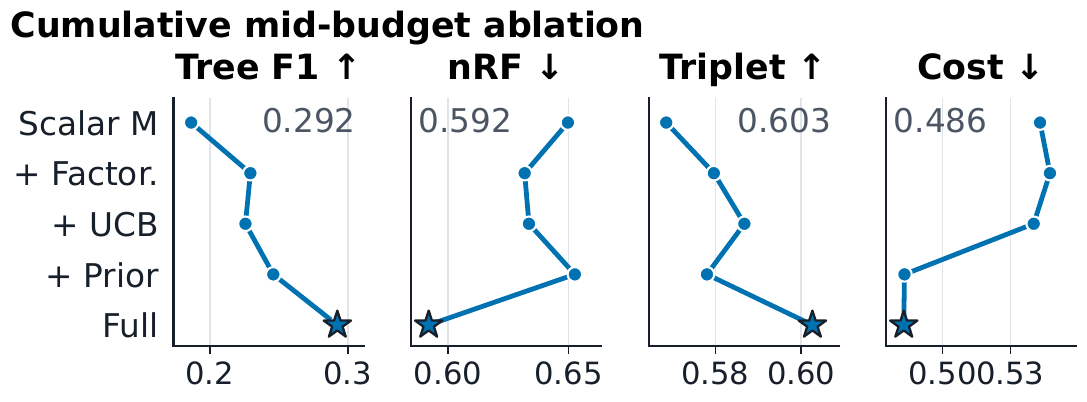}
\caption{Compact cumulative ablation at cap $0.55$.  Rows successively add
factorization, separate UCB widths, pre-action priors, and warm start; exact values
and the full module matrix are in Appendix Table~S6.}
\label{fig:ablation-effects}
\end{figure}

Figure~\ref{fig:factorization-diagnostics} addresses \textbf{H3}.  The
reliability diagrams show that $q$ stays closer to the calibration diagonal,
whereas $\rho$ has larger intermediate- and high-range departures.  A scalar
reward would obscure whether this mismatch comes from support or conditional
accuracy; factorization exposes the source.

Across the same 192 ordered Mid-budget instances, the factorized controller
accumulates a widening realized-utility advantage, showing that the gain
persists across routing decisions rather than only at the final point.

\subsection{Ablations}

Figure~\ref{fig:ablation-effects} addresses \textbf{H4}.  Starting from a
scalar-$M$ greedy controller, we cumulatively enable the four components that
define \algoname{}: $(i)$ explicit $\rho/q$ factorization, $(ii)$ separate UCB
widths, $(iii)$ pre-action prior features, and $(iv)$ route-complete warm start.
The full controller dominates the ablation anchor on every displayed metric in
this fixed mid-budget sequence, achieving the highest Tree F1 and triplet
agreement, the lowest nRF, and the lowest realized cost among the ablation
rows.

\revfix{The intermediate rows are non-monotone, so the ladder does not identify
isolated effects.  It shows that factorization produces the largest first-step
change and that the complete composition dominates the scalar anchor; isolated
marginal effects require one-at-a-time ablations.}

\textbf{One algorithm, multiple operating regimes.}
All three regimes share one two-head controller, feature whitelist, route
contracts, update rules, and support masks; only the budget regime and
acquisition exponents vary.

\section{Limitations and Responsible Reporting}

Our experiments study evidence routing in a controlled and auditable setting,
which necessarily bounds the scope of the current evaluation. The route library
and normalized cost ledger are fixed for reproducibility; deployment would
require recalibrating route cards and resource weights to local sequencing,
compute, latency, and operational conditions. The benchmark also adopts
predefined claim granularities and validated executors. Future work can extend
\algoname{} to evolving route libraries, additional claim types, and broader
microbial settings. Such extensions would broaden the empirical scope of the
framework and help characterize its behavior across more diverse evidence
conditions, resource regimes, and phylogenetic objectives.

\section{Conclusion}

\algoname{} frames evidence-adaptive phylogenetic inference as a contextual
bandit problem in which actions change not only cost but also the subset of
claims that become supportable.  Once this structure is made explicit, the right
decision decomposition is natural: estimate support coverage, estimate fidelity
conditional on support, and combine both with cost in an optimistic index.
On GTDB r226, this yields stronger quality--cost operating points than scalar
reward learning, fixed workflows, or LLM routing.  More broadly, adaptive
scientific systems should model how actions change the domain on which quality
is defined.

\bibliography{references}

\clearpage
\appendix
\setcounter{table}{0}
\setcounter{figure}{0}
\setcounter{equation}{0}
\setcounter{theorem}{0}
\renewcommand{\theequation}{S\arabic{equation}}
\setcounter{secnumdepth}{2}
\renewcommand{\thesection}{\Alph{section}}
\renewcommand{\thetable}{S\arabic{table}}
\renewcommand{\thefigure}{S\arabic{figure}}
\renewcommand{\thealgorithm}{S\arabic{algorithm}}
\setcounter{topnumber}{2}
\setcounter{bottomnumber}{2}
\setcounter{totalnumber}{4}
\setcounter{dbltopnumber}{2}
\renewcommand{\topfraction}{0.95}
\renewcommand{\bottomfraction}{0.85}
\renewcommand{\textfraction}{0.05}
\renewcommand{\floatpagefraction}{0.85}
\renewcommand{\dbltopfraction}{0.95}
\renewcommand{\dblfloatpagefraction}{0.85}
\setlength{\textfloatsep}{8pt plus 2pt minus 2pt}
\setlength{\floatsep}{7pt plus 2pt minus 2pt}
\setlength{\dbltextfloatsep}{8pt plus 2pt minus 2pt}
\setlength{\dblfloatsep}{7pt plus 2pt minus 2pt}
\makeatletter
\setlength{\@dblfptop}{0pt}
\setlength{\@dblfpsep}{7pt plus 2pt minus 2pt}
\setlength{\@dblfpbot}{0pt plus 1fil}
\makeatother

\twocolumn[{\vbox to \titlebox{%
  \hsize\textwidth
  \vskip 0.625in minus 0.125in
  \centering
  {\LARGE\bfseries
Technical Supplement for\\
\algoname: Contextual Bandits with Action-Dependent Support\\
for Evidence-Adaptive Phylogenetic Inference\par}
  \vskip 0.1in plus 0.5fil minus 0.05in
  {\Large\bfseries Yang Song, Lingfa Meng, Hao Wang, Samir Bhatt, Hengguan Huang\par}
  \vskip 1em plus 2fil
}}]

\section{Scope and Reporting Protocol}

This supplement details the main paper's benchmark construction, route
contracts, baseline implementations, experiment configuration, results, and
omitted proofs.  Table~\ref{tab:routes} contains the audited route
inventory.  Section~\ref{sec:quality-cost} and Figure~\ref{fig:operating}
contain the quality--cost analysis for \textbf{H2}.

\begin{table*}[t]
\centering
\footnotesize
\setlength{\tabcolsep}{3pt}
\renewcommand{\arraystretch}{0.94}
\begin{tabularx}{0.94\textwidth}{@{}lYYYl@{}}
\toprule
Route family & Pre-action evidence & Deterministic executor & Supported output & Nominal cost tier\\
\midrule
Metadata & metadata and assembly QC & distance scaffold & coarse clade / triage atoms & low\\
SSU & eligible short or reference SSU & NJ or reference placement & placement and resolved local relations & low--mid\\
Marker-lite & four-marker panel and QC & marker distance tree & retained-marker topology & low--mid\\
Hybrid & metadata, SSU, and markers & fixed metadata/SSU/marker workflow & union of eligible component claims & mid\\
bac120 / reference & eligible bac120 markers & FastTree, IQ-TREE, RAxML-NG, or placement & fine placement and local topology & high\\
\bottomrule
\end{tabularx}
\caption{Audited route families used in the benchmark. Eligibility and cost are
checked before scoring; an unavailable or over-budget route is removed from the
candidate set.}
\label{tab:routes}
\end{table*}

All three strata use independent regularized neural-linear heads for support
coverage $\rho$ and support-conditioned fidelity $q$, followed by
exponent-product acquisition.  The controller, feature specification, and
update procedure are shared across strata; only the active cap and acquisition
exponents listed in Table~\ref{tab:selected-config} vary.

Each operating point aggregates 192 rows: four folds with 18 ID and 30 OOD
templates per fold.  After repeated ID templates are deduplicated, the rows
contain 144 unique leaf sets.

\section{Detailed Benchmark Construction}
\label{sec:benchmark-construction}

\textbf{Construction units.}
The released benchmark uses three nested objects.  A \emph{source subtree} is a
selected, leaf-disjoint region of the GTDB reference tree.  A \emph{template}
is a sampled set of synthetic leaf identifiers drawn from one source subtree
and one fold pool.  An \emph{episode} pairs a template with one evidence track,
after applying that track's leaf-level eligibility rules.  Each template
therefore yields four core low-cost episodes and may additionally yield one
SSU-reference and one bac120 episode.  Unless noted otherwise, all counts below
refer to fold-specific instances; the same deterministic in-fold leaf set can
occur in more than one leave-one-subtree-out fold.

\subsection{Source data and gold-topology definition}

\textbf{Pinned source data.}
Construction is pinned to GTDB release r226.  We use the bacterial reference
tree, representative-genome metadata and taxonomy, representative SSU
sequences, and the representative bac120 alignment \citep{parks2026gtdb}.
Accessions and taxonomy are used only to discover and audit candidate clades.
Before fold export, each selected genome is mapped to a synthetic identifier of
the form \texttt{leaf\_XXXXX}; biological names and accessions are not exposed
to the router.

\textbf{Gold-tree handling.}
For each selected source subtree, the r226 bacterial tree is pruned to the
selected leaves.  The resulting subtree-level gold tree retains reference
branch lengths and synthetic leaf identifiers; internal reference labels are
removed from the public release.  During scoring, the gold tree and prediction
are further restricted to their common episode leaves.  Gold topology is thus
an evaluation-only reference, not an inference input.  Because bac120 evidence
is taken from the same GTDB release as the reference tree, the bac120 track is a
reference-backed upper layer rather than biologically independent ground truth.

\subsection{Candidate subtrees and disjoint suite selection}

\textbf{Candidate filtering.}
Candidate clades are enumerated from internal nodes of the GTDB species tree.
A candidate must contain 250--550 leaves and have family purity of at least
$0.90$.  An order-level fallback is admitted only when fewer than four eligible
family-level candidates exist; it must have order purity of at least $0.92$ and
span at least two families.  Every candidate must also have dominant-genus
fraction at most $0.80$, branch-depth diversity at least $0.02$, and at least
eight leaves eligible for each of the SSU-reference and bac120 tracks.

\textbf{Candidate ranking.}
Eligible candidates are ranked by the frozen score
\[
\begin{aligned}
s_{\mathrm{cand}}={}&\big[0.25s_{\mathrm{leaf}}+0.20s_{\mathrm{SSU}}
+0.20s_{\mathrm{bac120}}\\
&+0.10s_{\mathrm{quality}}+0.10s_{\mathrm{depth}}\\
&+0.15s_{\mathrm{separation}}-0.03\delta_{\mathrm{ord}}\big]_+ .
\end{aligned}
\]
Here $[z]_+=\max(z,0)$, and $\delta_{\mathrm{ord}}=1$ only for an order-level
fallback.  The component scores reward the preferred candidate-size range,
SSU-reference coverage, bac120 coverage, visible assembly quality,
branch-depth diversity, and topological separation from other eligible
candidates, respectively; each lies in $[0,1]$.

\textbf{Disjoint suite selection.}
We enumerate all four-way combinations among the top 48 ranked candidates and
reject any combination with overlapping leaves.  Remaining suites are ordered
lexicographically by the number of represented phyla, the number of represented
orders, and the frozen objective
\[
s_{\mathrm{suite}}=0.55\,\overline{s}_{\mathrm{cand}}
+0.30\,\overline{d}_{\mathrm{top}}+0.15s_{\mathrm{cov}},
\]
where $\overline{d}_{\mathrm{top}}$ is mean normalized pairwise topological
separation and $s_{\mathrm{cov}}$ is coverage-profile diversity.  The four
selected source pools contain 392, 302, 369, and 333 leaves,
respectively (1,396 total).  Of these,
1,174 (84.1\%) satisfy the SSU-reference eligibility rule and 1,325 (94.9\%)
satisfy the bac120 eligibility rule.

\subsection{Template sampling and fold construction}

\textbf{Leaf-pool construction.}
The evaluation uses four leave-one-subtree-out folds.  In each fold, all leaves
from one selected subtree form the OOD source pool.  For each of the other three
subtrees, leaves are assigned to mutually disjoint train, development, and ID
pools in a nominal 60/20/20 ratio.  Exact targets are adjusted only when needed
to support the maximum 64-leaf template in development and ID.  Allocation is
stratified jointly by branch-depth quartile, quality tier, SSU-reference
eligibility, and bac120 eligibility.  Within each stratum, leaves are ordered by
the SHA-1 digest of the tuple (release version, subtree code, synthetic leaf
identifier), making the allocation deterministic.  The released audits report
zero pairwise leaf or template overlap among train, development, ID, and OOD
subsets within every fold.

\textbf{Fold templates.}
Templates are sampled independently within each pool, with target leaf counts
8, 16, 32, and 64 and balanced easy, medium, and hard difficulty targets based
on visible quality and modality availability.  Each non-held-out subtree
contributes 18 train, 6 development, and 6 ID templates; the held-out subtree
contributes 30 OOD templates.  Each fold therefore contains 54 train, 18
development, 18 ID, and 30 OOD templates, or 120 fold-template instances; the
four folds contain 480 instances in total.  The deterministic in-fold leaf sets
recur in the three folds in which their source subtree is not held out.
Consequently, the 192 reported ID/OOD instances correspond to 144 unique leaf
sets after deduplication, as stated in Section~A.

\subsection{Evidence-track construction}

\textbf{Core low-cost tracks.}
Every template is materialized into four core tracks without first removing
leaves that lack a particular modality.
\begin{itemize}
    \item \textbf{Metadata backoff} contains only the permitted per-leaf
    assembly and sequence-availability fields.
    \item \textbf{SSU short} contains a centered fragment of at most 250 bp for
    each leaf with an available SSU sequence.  Leaves without SSU remain in the
    episode and are listed explicitly in \texttt{missing\_ssu\_leaf\_ids}.
    \item \textbf{Marker lite} summarizes PF00380.20, PF00410.20,
    PF00466.21, and PF01025.20 by marker presence, sequence length, and GC
    content.  Missing markers are represented by an explicit presence flag.
    \item \textbf{Low-cost hybrid} exposes the metadata, short-SSU, and
    marker-lite files permitted by the hybrid route contract.
\end{itemize}

\textbf{Optional stronger tracks.}
An SSU-reference episode retains only leaves with an available SSU sequence of
at least 1,200 bp and is emitted only when at least eight leaves remain.  A
bac120 episode retains only leaves with an available alignment row, at least 100
markers, completeness at least 90, and contamination at most 5; it is likewise
emitted only when at least eight leaves remain.  Optional episodes can therefore
be smaller than their source templates.  Missing optional tracks are neither
imputed nor counted as observed episodes.  Table~\ref{tab:dataset-counts}
reports the resulting composition.

\begin{table}[t]
\centering
\footnotesize
\setlength{\tabcolsep}{3pt}
\begin{tabular}{@{}lrrrr@{}}
\toprule
Split & Templates & Core & SSU/bac120 & All episodes\\
\midrule
Train & 216 & 864 & 99/150 & 1,113\\
Development & 72 & 288 & 30/48 & 366\\
ID evaluation & 72 & 288 & 36/48 & 372\\
OOD evaluation & 120 & 480 & 57/85 & 622\\
\midrule
Total & 480 & 1,920 & 222/331 & 2,473\\
\bottomrule
\end{tabular}
\caption{Final benchmark composition in fold-specific instances.  Core equals
four episodes per template.  The paired column gives SSU-reference and bac120
episode counts, respectively; optional tracks are filtered rather than
imputed.}
\label{tab:dataset-counts}
\end{table}

\subsection{Pre-action inputs and evaluation-only gold data}

\textbf{Allowed pre-action view.}
The permitted leaf-level fields from which the numeric case vector $x_t$ is
deterministically summarized are completeness, contamination, genome size, GC
content, contig count, HQ-MIMAG status, SSU presence and length, marker count,
and quality tier.  Pre-action eligibility flags, the active resource cap, and
modality constraints form $b_t$; the requested claim forms $I_t$; and a short
availability summary forms $E_t$.  For each candidate action, the route card
$D_a$ declares the evidence view, deterministic executor, eligibility
predicate, supported claim scope, fallback behavior, and ledger cost.  Frozen
pre-action prior features and the route encoding are also permitted.

\textbf{Bookkeeping and evaluation-only fields.}
The release retains \texttt{episode\_id}, \texttt{template\_id},
\texttt{subtree\_code}, fold and split labels, difficulty labels, and file paths
for indexing and audit, but the strict feature whitelist does not supply them to
the model.  Source accessions and taxonomy are absent from public payloads.
Gold trees and \texttt{gold\_tree\_relpath}, executor outputs, selected-action
outcomes, and all post-action metrics are restricted to scoring and audit.

\textbf{Concrete pre-action context examples.}
The following records are taken directly from fold A's ID split.
\begin{itemize}
    \item \textbf{Short-SSU case (\texttt{ep\_00370},
    \texttt{template\_0073}).}  The template contains eight leaves.  Its
    numeric context $x_t$ includes completeness from 73.81 to 99.09,
    contamination from 0 to 2.47, and marker count from 336 to 376.  Five leaves
    provide centered 250-bp SSU fragments and three are explicitly marked
    missing.  For a cap-$0.25$ request, $b_t$ records the cap and modality
    availability, $I_t$ requests rooted-triplet relations over the eight-leaf
    panel, and $E_t$ summarizes five-of-eight short-SSU coverage.  The SSU-NJ
    card $D_a$ declares the short-SSU view, neighbor-joining executor,
    missing-evidence fallback, supported local relations, and ledger cost $0.15$.
    \item \textbf{bac120 case (\texttt{ep\_00377},
    \texttt{template\_0074}).}  The source template contains 16 leaves; the
    bac120 eligibility filter retains 14.  For the retained leaves, $x_t$
    includes completeness from 93.87 to 100.00, contamination from 0 to 2.06,
    and marker count from 334 to 376.  For a cap-$1.00$ request, $b_t$ permits
    bac120 evidence, $I_t$ requests fine local topology, and $E_t$ records that
    the alignment covers all 14 retained leaves.  The RAxML-NG card $D_a$ pairs
    this evidence with maximum-likelihood search under \texttt{LG+G},
    fine-topology support, and ledger cost $1.00$.
\end{itemize}

Gold data are never supplied to the router, and all inference-time leaf labels
are synthetic.  Of the 1,396 leaves in the four selected source pools, 1,307
appear in at least one fold template (93.6\%).  This represented pool contains
1,133 high-, 158 medium-, and 16 low-quality leaves; 942 satisfy HQ-MIMAG,
1,157 have an SSU sequence, 1,085 satisfy the SSU-reference eligibility rule,
and 1,236 satisfy the bac120 eligibility rule.

\section{Architectures and Training Details}
\label{sec:architecture-training}

This section describes the route-conditioned input representation, the shared
feature encoder, and the training and feedback protocol used by all three
reported operating points.  The architecture is fixed across Low, Mid, and
High; the operating points differ only in the active cap and acquisition
exponents reported in Table~\ref{tab:selected-config}.

\subsection{Pre-action input processing and route representation}

\textbf{Action contract and feasibility.}
Each route card $D_a$ fixes the evidence view, deterministic executor,
eligibility predicate, supported claim scope, fallback behavior, and ledger
cost before selection.  Declared eligibility and the active resource cap are
applied first, producing $\cA_t$; an unavailable or over-budget route is never
passed to the learned scorer.  The normalized acquisition cost is
$C_t(a)=c_t(a)/B_t$, where $c_t(a)$ is the predeclared raw ledger cost and $B_t$
is the active resource cap.  In Table~\ref{tab:routes}, the nominal cost tier is
a coarse route-family summary of the predeclared raw ledger costs spanned by
that family's implementations, rather than a realized-cost stratum used to
report the main results.  Exact route-level ledger costs appear in
Table~\ref{tab:executor-impl}.  The ledger is not intended as monetary or
hardware pricing.

\textbf{Numeric, route, and interaction features.}
The numeric block $x_t$ contains only pre-action case diagnostics, while $b_t$
records resource and modality constraints.  Numeric transformations and
categorical levels are fitted on the route-complete warm-start partition and
then frozen.  The action block $e_a$ jointly encodes route identity and the
active cap.  When enabled by the frozen feature specification, the design also
contains route-by-numeric interactions $x_t\otimes e_a$.  These fields are
constructed before any route is executed.

\textbf{Frozen semantic prior.}
For each feasible case--route pair, the frozen Qwen3-14B model reads the task
instruction $I_t$, pre-action evidence summary $E_t$, and route card $D_a$, and
returns
\[
\pi_t(a)=\bigl(\pi_t^\rho(a),\pi_t^q(a),\kappa_t(a),r_t(a)\bigr).
\]
The four fields represent semantic coverage and fidelity priors, confidence,
and route rank.  They are cached before configuration search and are used only
as input features.  In particular, $(I_t,E_t,D_a)$ are inputs to the prior
generator; they are not appended a second time after the structured prior has
been formed.  The complete encoder input and shared representation are
\begin{equation}
\begin{aligned}
v_t(a)=\bigl[&x_t,b_t,e_a,C_t(a),\pi_t^\rho(a),\pi_t^q(a),\\
&\kappa_t(a),r_t(a),x_t\otimes e_a\bigr],\\
z_t(a)&=\phi_\theta\bigl(v_t(a)\bigr)\in\mathbb R^d.
\end{aligned}
\label{eq:supp-representation}
\end{equation}
A strict whitelist removes source accessions, taxonomy, subtree and fold
identifiers, gold topology, oracle actions, executor outputs, Tree F1, nRF,
Triplet, and every other post-action field.
At selection time, the uncertainty for each feasible route is computed from
this pre-action representation and the ridge state available before the route
executes; it therefore uses no current-round outcome.  Section~C.2 gives the
corresponding head-specific formula.

\subsection{Shared encoder and factorized neural-linear heads}

\textbf{Shared feature encoder.}
The implementation uses a two-hidden-layer multilayer perceptron with widths
64 and 32 and ReLU activations for $\phi_\theta$.  The encoder is optimized with
Adam at learning rate $10^{-3}$, $\ell_2$ coefficient $10^{-4}$, and at most
300 iterations, with early stopping.  It is fitted once on route-complete
warm-start rows for which both factor targets are defined and then frozen.
Consequently, online learning changes only the two linear head states and does
not refit the nonlinear representation.

\textbf{Two-head prediction architecture.}
Both heads receive exactly the same $z_t(a)$ but maintain independent ridge
states $(V_{\rho,t},g_{\rho,t})$ and $(V_{q,t},g_{q,t})$.  The coverage head is
initialized with every route-complete $\rho$ label.  The fidelity head is
initialized only where $\eta=\mathbf 1\{|S|>0\}=1$.  For
$j\in\{\rho,q\}$, the head computes
\[
\widehat\theta_{j,t}=V_{j,t}^{-1}g_{j,t},\qquad
s_{j,t}(a)=\sqrt{z_t(a)^\top V_{j,t}^{-1}z_t(a)},
\]
followed by the clipped optimistic estimate
\[
\widetilde j_t(a)=
[z_t(a)^\top\widehat\theta_{j,t}+\beta_j s_{j,t}(a)]_{[0,1]}.
\]
There is no third support-mass head and no predictor for Tree F1, nRF, or
Triplet.  The unexponentiated support mass is the derived evaluation quantity
$M=\rho q$; the exponents $p_\rho$ and $p_q$ are applied only in the
acquisition score.

\subsection{Warm start, online update, and evaluation boundary}

\textbf{Offline training.}
Route-complete records supply supervised targets for every eligible route in
the warm-start partition.  They train the shared encoder and initialize the two
ridge heads.  Qwen parameters remain frozen, and cached priors are never
regenerated inside a hyperparameter trial.  The acquisition contains neither a
manual route bias nor an additive prior bonus.

\textbf{Selected-route feedback.}
After warm start, each fold maintains its own state.  The router filters the
action set, scores every feasible route, and executes exactly one route.  The
coverage state is updated from that route on every round; the fidelity state is
updated only when the observed support set is nonempty.  No outcome from an
unselected route is exposed to either head.  This preserves the bandit feedback
boundary used in the main text.

\textbf{Training and evaluation targets.}
The two training labels are support coverage
$\rho=|S(a)|/|\cO|$ and support-conditioned fidelity
$q=\sum_{\omega\in S(a)}f(\omega,a)/(|S(a)|\vee1)$.  Tree F1, nRF, and
Triplet are computed only after execution for configuration ranking and final
reporting.  They are not feature columns, training targets, cached LLM fields,
or online feedback.

\subsection{Pseudocode summary}

Algorithm~\ref{alg:supp-procedure} summarizes the common warm start, routing,
and masked-update procedure.  It uses the same representation and two-head
architecture for all reported operating points.

\begin{algorithm}[H]
\caption{Complete \algoname{} warm start, routing, and masked update}
\label{alg:supp-procedure}
\footnotesize
\begin{algorithmic}[1]
\Require whitelisted encoder $\phi_\theta$; route cards $\{D_a\}_{a\in\cA}$;
route-complete ledger $\mathcal D_0$; ridge $\lambda_0$; exploration
multipliers $\beta_\rho,\beta_q$; exponents $p_\rho,p_q$; cost weight $\lambda$
\Ensure route decisions and selected-route update history
\State initialize $(V_{j,1},g_{j,1})_{j\in\{\rho,q\}}$ from $\mathcal D_0$,
masking every $q$ target with $\eta=\mathbf 1\{|S|>0\}$
\For{$t=1,\ldots,T$}
    \State form $\cA_t$ using declared route eligibility and hard caps
    \ForAll{$a\in\cA_t$}
        \State obtain cached pre-action prior $\pi_t(a)$ from $(I_t,E_t,D_a)$
        \Statex \hspace{\algorithmicindent}
        $\pi_t(a)=(\pi_t^\rho(a),\pi_t^q(a),\kappa_t(a),r_t(a))$
        \State encode $z_t(a)=\phi_\theta([x_t,b_t,e_a,C_t(a),
        \pi_t(a),x_t\otimes e_a])$
        \ForAll{$j\in\{\rho,q\}$}
            \State $\widehat\theta_{j,t}\gets V_{j,t}^{-1}g_{j,t}$,
            $s_{j,t}(a)\gets\|z_t(a)\|_{V_{j,t}^{-1}}$
            \State $\widetilde j_t(a)\gets
            \unitclip{z_t(a)^\top\widehat\theta_{j,t}+\beta_j s_{j,t}(a)}$
        \EndFor
        \State $U_t(a)\gets\widetilde\rho_t(a)^{p_\rho}
        \widetilde q_t(a)^{p_q}-\lambda C_t(a)$
    \EndFor
    \State $a_t\gets\arg\max_{a\in\cA_t}U_t(a)$ using the frozen tie order;
    execute only $a_t$
    \State observe $y_t^\rho(a_t)$ and, when
    $\eta_t=\mathbf 1\{|S_t(a_t)|>0\}=1$, observe $y_t^q(a_t)$
    \State $V_{\rho,t+1}\gets V_{\rho,t}+z_t(a_t)z_t(a_t)^\top$;
    $g_{\rho,t+1}\gets g_{\rho,t}+z_t(a_t)y_t^\rho(a_t)$
    \If{$\eta_t=1$}
        \State $V_{q,t+1}\gets V_{q,t}+z_t(a_t)z_t(a_t)^\top$;
        $g_{q,t+1}\gets g_{q,t}+z_t(a_t)y_t^q(a_t)$
    \Else
        \State $(V_{q,t+1},g_{q,t+1})\gets(V_{q,t},g_{q,t})$
    \EndIf
\EndFor
\end{algorithmic}
\end{algorithm}

\begin{table*}[t!]
\centering
\small
\setlength{\tabcolsep}{4pt}
\begin{tabularx}{\textwidth}{@{}lYl@{}}
\toprule
Public name & Implementation used in this benchmark & Nominal route cost\\
\midrule
Metadata NJ &
Neighbor joining on the frozen pre-action metadata distance matrix
\citep{saitou1987neighbor}. & 0.05\\
Metadata UPGMA &
Average-linkage UPGMA on the same metadata distance
\citep{sokal1958upgma}. & 0.05\\
SSU NJ &
Pairwise short-SSU distance followed by neighbor joining; missing leaves use
the declared backoff. & 0.15\\
Weighted Metadata--Marker NJ &
Neighbor joining on an equal-weight metadata/marker distance matrix. & 0.20\\
Marker-Lite NJ &
Neighbor joining on the four-marker-lite distance. & 0.25\\
Weighted Hybrid UPGMA &
UPGMA on metadata/marker/SSU distances with frozen weights
0.35/0.35/0.30. & 0.35\\
SSU-Anchor NJ &
SSU coverage gate with marker-lite backoff; threshold
$\max(4,\lfloor n/2\rfloor)$. & 0.35\\
FastTree 2 (SSU) &
MAFFT alignment followed by nucleotide FastTree 2 with
\texttt{-nt -gtr} \citep{katoh2013mafft,price2010fasttree}. & 0.55\\
EPA-ng &
Route-eligible reference alignment followed by EPA-ng placement and fixed tree
materialization \citep{barbera2019epang}. & 0.55\\
APPLES-2 &
Distance placement against the reference alignment and tree used for EPA-ng
\citep{balaban2020apples,balaban2022apples2}. & 0.55\\
FastTree 2 (bac120) &
Protein bac120 FastTree 2 with \texttt{-lg}. & 1.00\\
IQ-TREE 2 (bac120) &
Protein search with \texttt{-st AA -m LG+G -fast -nt 1 -redo}
\citep{minh2020iqtree2}. & 1.00\\
RAxML-NG (bac120) &
Protein bac120 maximum-likelihood search under \texttt{LG+G}
\citep{kozlov2019raxmlng}. & 1.00\\
\bottomrule
\end{tabularx}
\caption{Action-library implementations for fixed scientific executors.
Table~\ref{tab:all-results} reports standalone baselines only for executors
included in Main Table~1; the remaining entries are routes available to the
routing methods.  Costs are benchmark-ledger values declared before execution.
}
\label{tab:executor-impl}
\end{table*}

\section{Implementation Details}
\label{sec:implementation-details}

The experiments were implemented in Python 3.11.15 using NumPy 2.4.3,
pandas 3.0.2, SciPy 1.17.1, scikit-learn 1.8.0, PyTorch 2.4.1,
Transformers 5.5.4, and Biopython 1.87.  The neural-linear heads and classical
routing controls use CPU-compatible numerical routines; GPUs are used primarily
for the frozen language model and LLM routing baselines.

\subsection{Language-model runtime and compute environment}

Experiments ran on Linux 5.15 with two AMD EPYC 7262 sockets (16 physical
cores/32 threads), 251~GiB RAM, and eight NVIDIA RTX A5000 24-GB GPUs (driver
535.216.03).  Each fold worker was assigned two GPUs, allowing the four folds
to run independently.

All semantic priors and LLM baseline decisions use the same local Qwen3-14B
checkpoint \citep{yang2025qwen3}.  The model is loaded in bfloat16 with Hugging
Face balanced device mapping, evaluation mode, deterministic decoding, and
thinking disabled.  Inputs are truncated at 4,096 tokens; generated baseline
responses are limited to 256 new tokens.  All runs are fully offline: no
external model service or API is used during prior construction, training,
configuration search, or evaluation.  Priors are computed once and cached;
Qwen is not invoked again for each neural-linear configuration.

\subsection{Fixed scientific executors}
\label{sec:fixed-executors}

Table~\ref{tab:executor-impl} records the deterministic route implementations
and their predeclared ledger costs.  The same executor contract is used whether
a route is evaluated alone or selected by a routing policy.

\begin{figure*}[t!]
\centering
\includegraphics[width=0.96\textwidth]{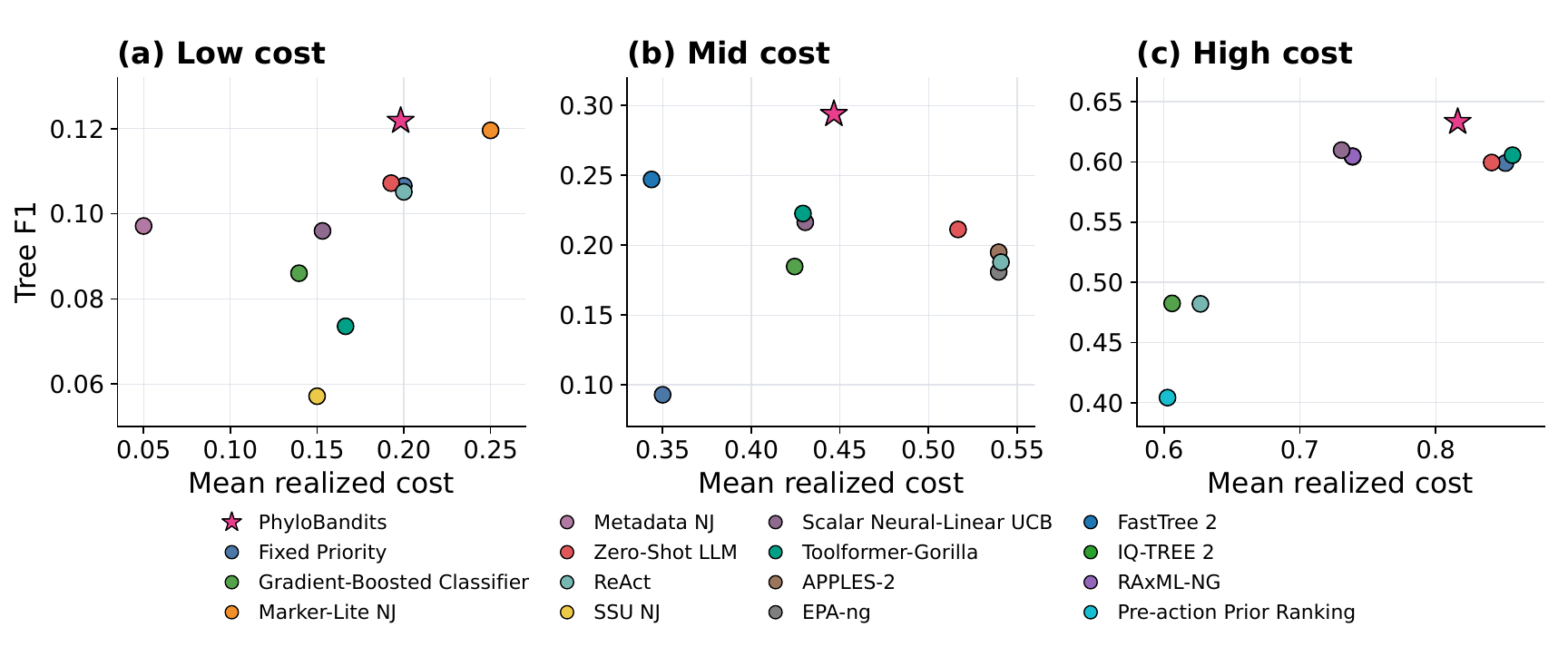}
\caption{Quality--cost operating points.  Realized cost versus Tree F1 for the
31 method--stratum rows in Table~\ref{tab:all-results}.}
\label{fig:operating}
\end{figure*}

\subsection{Routing controls}
\label{sec:baselines}

Every routing control is evaluated separately under one active cap
$B\in\{0.25,0.55,1.00\}$.  Eligibility and the active cap define the feasible
set before selection.  Thus, the same method name may occur in more than one
realized-cost block, but each occurrence is a distinct cap-conditioned run.

\textbf{Fixed-priority routers.}
The low-cost version scans a frozen inexpensive-route ordering and selects the
first eligible route.  The second version scans RAxML-NG, IQ-TREE 2,
EPA-ng, APPLES-2, and then the frozen lower-cost route ordering, subject to
eligibility and the active resource cap.

\textbf{Gradient-Boosted Classifier.}
A histogram gradient-boosting classifier predicts the route from train-only
pre-action features (learning rate 0.05, 200 iterations, at most 31 leaves);
ineligible predictions fall back through a frozen ordering
\citep{friedman2001gradient,pedregosa2011scikit}.

\textbf{Scalar Neural-Linear UCB.}
This control uses the same pre-action feature specification and neural-linear
UCB machinery as \algoname{}, but models a single route-level reward with a
single UCB uncertainty estimate rather than separate uncertainty in support
coverage and support-conditioned fidelity \citep{zhou2020neuralucb}.

\textbf{Pre-action Prior Ranking and Zero-Shot LLM.}
The prior-rank control chooses the highest frozen pre-action route rank.
The zero-shot control requests one strict-JSON route decision from Qwen3-14B,
using the same pre-action context, route cards, eligibility rules, and active
cap as the proposed method.  An invalid response falls back to the frozen
feasible priority order.

\textbf{ReAct.}
ReAct uses an iterative Action/Observation loop with at most seven actions;
observations contain only declared availability, eligibility, cost, and
route-card text \citep{yao2023react}.  It uses deterministic decoding and the
same validated fallback as the other LLM selectors.

\textbf{Toolformer--Gorilla.}
This task-adapted API-routing baseline combines Toolformer-style candidate-call
filtering with Gorilla-style route-document retrieval
\citep{schick2023toolformer,patil2024gorilla}.  Candidate tool calls are formed
from the training partition and retained by nonnegative language-model loss
gain.  At evaluation, the model retrieves a route document and emits one
validated call under the common eligibility and budget rules.

\subsection{Evaluation measures and configuration selection}

Tree F1 compares compatible \revfix{rooted-cluster sets}; nRF is normalized
Robinson--Foulds distance on \revfix{rooted-cluster symmetric difference}; and
Triplet is rooted triplet agreement
\citep{robinson1981comparison,critchlow1996triples}.  These measures are
interpreted jointly with support coverage because they are evaluated after
common-leaf pruning.  The main paper reports Tree F1, nRF, Triplet, and realized
raw ledger cost.

Every trial is one complete configuration; metrics from different trials are
never spliced.  The search first rejects any configuration with an invalid or
over-budget selection, then applies the frozen ranking rule to Tree F1
(higher), nRF (lower), and Triplet (higher) against the fixed comparators.  For
each active cap, only the acquisition exponents are varied; the shared encoder,
two head definitions, exploration multipliers, cost coefficient, ridge
initialization, update weights, and tie order remain fixed.

The operating utility in Main Eq.~(3) belongs to an exponentiated
conditional-mean surrogate family.  Its unit-exponent special case
$p_\rho=p_q=1$ reduces to a conditional-mean product surrogate; it is not a
selected experimental configuration.  The reported runs use the cap-specific
positive exponents selected from the grids in Table~\ref{tab:hpo-grid}.

\begin{table}[b!]
\centering
\footnotesize
\setlength{\tabcolsep}{2.5pt}
\begin{tabularx}{\columnwidth}{@{}lY@{}}
\toprule
Cap & Acquisition-exponent grid (selected values in bold)\\
\midrule
Low ($B=0.25$) &
$p_\rho:\{\mathbf{0.5},1\}$;
$p_q:\{0.25,0.5,1,1.5,2,2.5,3,\mathbf{4}\}$.\\
Mid ($B=0.55$) &
$p_\rho:\{0.0001,0.00025,\mathbf{0.0005},0.001,0.0025\}$;
$p_q:\{2,2.5,3,3.5,\mathbf{4},5\}$.\\
High ($B=1.00$) &
$p_\rho:\{0.25,\mathbf{0.4},0.5,0.6,0.8,1\}$;
$p_q:\{3,4,\mathbf{5},6,7,8\}$.\\
\bottomrule
\end{tabularx}
\caption{Acquisition-exponent grids and selected values for the three active
caps.  The selected settings use the same two-head controller, feature
whitelist, route contracts, exploration settings, cost coefficient, update
rules, support mask, and frozen tie order; only $B$, $p_\rho$, and $p_q$ vary.}
\label{tab:hpo-grid}
\label{tab:selected-config}
\end{table}

\section{Detailed Main-Table Results}

Table~\ref{tab:all-results} gives the exact values underlying Main
Table~1.  Its 31 rows have the same method names and order as the main table;
each main-table value equals the corresponding value below rounded to the
displayed precision.  Each row appears once, in the block determined solely by
its mean realized raw ledger cost $\bar c$.  For a method that selects among
routes, ``Source cap'' records the unique cap $B$ that defined its feasible
source action space in that run.  A dash denotes a standalone executor with a
singleton action rather than a routing action space.  For the standalone
FastTree controls, this singleton is a fixed workflow whose route contract
includes the SSU-NJ backoff at raw ledger cost $0.15$ when the named optional
evidence track is ineligible; the backoff is part of that fixed workflow, not an
additional action selected by a router.  Mean realized cost is computed over all
192 ID and OOD evaluation instances, rather than only those eligible for the
named track.  Consequently, FastTree 2 (SSU) has
$(93\times0.55+99\times0.15)/192=0.343750$, while each bac120 executor has
$(133\times1.00+59\times0.15)/192=0.738802$ after rounding.  Thus source cap,
realized-cost stratum, and realized cost are reported separately in the same
table.

\begin{table*}[t!]
\centering
\scriptsize
\setlength{\tabcolsep}{3.2pt}
\renewcommand{\arraystretch}{0.86}
\begin{tabularx}{\textwidth}{@{}Ylrrrr@{}}
\toprule
Method & Source cap $B$ & Tree F1 $\uparrow$ & nRF $\downarrow$ &
Triplet $\uparrow$ & Cost $\downarrow$\\
\midrule
\multicolumn{6}{@{}l}{\emph{Low realized cost: $\bar c\le0.25$}}\\[-1pt]
Fixed Priority & 0.25 & 0.106567 & 0.893433 & 0.429426 & 0.200000\\
Gradient-Boosted Classifier & 0.25 & 0.086050 & 0.824180 & 0.438131 & 0.139583\\
Marker-Lite NJ & --- & 0.119600 & 0.880400 & 0.434205 & 0.250000\\
Metadata NJ & --- & 0.097147 & 0.902853 & 0.418392 & \textbf{0.050000}\\
Zero-Shot LLM & 0.25 & 0.107214 & 0.846144 & 0.425751 & 0.192708\\
ReAct & 0.25 & 0.105162 & 0.862015 & 0.430093 & 0.200000\\
SSU NJ & --- & 0.057165 & \textbf{0.709001} & 0.413698 & 0.150000\\
Scalar Neural-Linear UCB & 0.25 & 0.095989 & 0.820336 & 0.433274 & 0.153125\\
Toolformer--Gorilla & 0.25 & 0.073590 & 0.781460 & 0.427065 & 0.166406\\
\textbf{\algoname{} (ours)} & 0.25 & \textbf{0.121834} & 0.804058 &
\textbf{0.443591} & 0.198177\\
\midrule
\multicolumn{6}{@{}l}{\emph{Mid realized cost: $0.25<\bar c\le0.55$}}\\[-1pt]
APPLES-2 & --- & 0.194958 & 0.639524 & 0.564435 & 0.539583\\
EPA-ng & --- & 0.180873 & 0.654853 & 0.560188 & 0.539583\\
FastTree 2 (SSU) & --- & 0.247063 & 0.601605 & 0.556282 & \textbf{0.343750}\\
Fixed Priority & 0.55 & 0.092872 & 0.907128 & 0.424237 & 0.350000\\
Gradient-Boosted Classifier & 0.55 & 0.184703 & 0.705971 & 0.555158 & 0.424479\\
Zero-Shot LLM & 0.55 & 0.211265 & 0.652304 & 0.574086 & 0.516667\\
ReAct & 0.55 & 0.187818 & 0.659020 & 0.562451 & 0.540885\\
Scalar Neural-Linear UCB & 0.55 & 0.216411 & 0.682448 & 0.572312 & 0.430469\\
Toolformer--Gorilla & 0.55 & 0.222669 & 0.761400 & 0.522919 & 0.429167\\
\textbf{\algoname{} (ours)} & 0.55 & \textbf{0.293885} &
\textbf{0.588952} & \textbf{0.593833} & 0.446615\\
\midrule
\multicolumn{6}{@{}l}{\emph{High realized cost: $0.55<\bar c\le1$}}\\[-1pt]
FastTree 2 (bac120) & --- & 0.604722 & 0.310352 & 0.764555 & 0.738802\\
IQ-TREE 2 (bac120) & --- & 0.604185 & 0.310889 & 0.765401 & 0.738802\\
RAxML-NG (bac120) & --- & 0.604567 & 0.310507 & 0.765901 & 0.738802\\
Fixed Priority & 1.00 & 0.599021 & 0.318136 & 0.762701 & 0.851302\\
Gradient-Boosted Classifier & 1.00 & 0.482439 & 0.393182 & 0.683979 & 0.605990\\
Pre-action Prior Ranking & 1.00 & 0.404169 & 0.537883 & 0.637334 & \textbf{0.602604}\\
Zero-Shot LLM & 1.00 & 0.599475 & 0.327724 & 0.762314 & 0.841146\\
ReAct & 1.00 & 0.482053 & 0.471390 & 0.687348 & 0.626823\\
Scalar Neural-Linear UCB & 1.00 & 0.609711 & 0.355108 & 0.764748 & 0.730729\\
Toolformer--Gorilla & 1.00 & 0.605532 & 0.324646 & 0.760968 & 0.856510\\
\textbf{\algoname{} (ours)} & 1.00 & \textbf{0.633206} &
\textbf{0.307302} & \textbf{0.779216} & 0.816146\\
\bottomrule
\end{tabularx}
\caption{Exact values underlying the Low, Mid, and High blocks of Main
Table~1.  Blocks are assigned by mean realized raw ledger cost $\bar c$.
For routing methods, Source cap $B$ is the cap used to form the feasible action
set for that run; ``---'' denotes a standalone executor with no route-selection
action space.  Bold marks the best value within each realized-cost stratum.}
\label{tab:all-results}
\end{table*}

\begin{table*}[t!]
\centering
\small
\setlength{\tabcolsep}{4pt}
\begin{tabular}{@{}lccccrrrr@{}}
\toprule
& \multicolumn{4}{c}{Enabled modules} &
\multicolumn{4}{c}{Mid-budget result}\\
\cmidrule(lr){2-5}\cmidrule(l){6-9}
Setting & Fact. & UCB & Prior & Warm &
Tree F1 $\uparrow$ & nRF $\downarrow$ & Triplet $\uparrow$ & Cost $\downarrow$\\
\midrule
Scalar $M$ & $-$ & $-$ & $-$ & $-$ &
0.186469 & 0.649693 & 0.560671 & 0.535937\\
Factorized & $+$ & $-$ & $-$ & $-$ &
0.229370 & 0.631756 & 0.574547 & 0.539583\\
Separate UCB & $+$ & $+$ & $-$ & $-$ &
0.225788 & 0.633546 & 0.583437 & 0.533594\\
Pre-action prior & $+$ & $+$ & $+$ & $-$ &
0.245984 & 0.652574 & 0.572527 & 0.485937\\
\textbf{Full} & $\boldsymbol{+}$ & $\boldsymbol{+}$ &
$\boldsymbol{+}$ & $\boldsymbol{+}$ &
\textbf{0.292368} & \textbf{0.591976} & \textbf{0.603252} &
\textbf{0.485677}\\
\bottomrule
\end{tabular}
\caption{Exact Mid-budget exponent ablation at cap $0.55$.  Fact., UCB,
Prior, and Warm denote $\rho/q$ factorization, separate uncertainty widths,
pre-action prior features, and route-complete warm start.}
\label{tab:ablation-details}
\end{table*}

\subsection{Quality--cost operating-point diagnostics}
\label{sec:quality-cost}

Figure~\ref{fig:operating} addresses \textbf{H2} by plotting realized cost
against Tree F1 in each stratum.  \algoname{} reaches Tree F1 values
0.121834, 0.293885, and 0.633206 at realized costs 0.198177, 0.446615, and 0.816146
for Low, Mid, and High, respectively.  The best non-\algoname{} Tree F1 values
are 0.119600 (Marker-Lite NJ), 0.247063 (FastTree 2 (SSU)), and 0.609711
(Scalar Neural-Linear UCB), giving absolute differences of 0.002234, 0.046822,
and 0.023495.  These comparisons establish Tree F1 at each reported cost
stratum; they do not claim minimum-cost performance.

\noindent\begin{minipage}{\columnwidth}
\subsection{Mid-budget component ablation}

Table~\ref{tab:ablation-details} gives the exact values underlying the
cumulative ablation figure in the main paper.  Every row uses the same cap,
$B=0.55$.  The Full ablation row (Tree F1 0.292368) is generated by the
ablation configuration and is distinct from the reported Mid row (Tree F1
0.293885) in Table~\ref{tab:all-results}.
\end{minipage}

\FloatBarrier
\section{Proof for Positive Exponents}
\label{sec:proof}

\revfix{Throughout this proof, the unbarred symbols $\rho_t(a)$ and
$q_t(a)$ denote the conditional mean factors $\bar\rho_t(a)$ and
$\bar q_t(a)$ from the main text.  We also assume that support nonemptiness is
deterministic for a fixed case--route pair.}
For $j\in\{\rho,q\}$ let $p_j>0$,
$\kappa_j=\min\{1,p_j\}$, $L_j=\max\{1,p_j\}$, and
$s_{j,t}(a)=\|z_t(a)\|_{V_{j,t}^{-1}}$.
Let $m_{\rho,t}=1$, $m_{q,t}=\mathbf{1}\{\rho_t(a_t)>0\}$,
$\mathcal I_j=\{t:m_{j,t}=1\}$, and $T_j=|\mathcal I_j|$.
All factors and clipped confidence bounds lie in $[0,1]$.

\begin{lemma}[Power continuity]
\label{lem:power}
For every $u,v\in[0,1]$ and $p>0$,
\[
\begin{aligned}
|u^p-v^p|&\le L_p|u-v|^{\kappa_p},\\
\kappa_p&=\min\{1,p\},\qquad L_p=\max\{1,p\}.
\end{aligned}
\]
\end{lemma}

\begin{proof}
If $0<p\le1$, concavity and subadditivity of $x^p$ give
$|u^p-v^p|\le|u-v|^p$.  If $p\ge1$, the mean-value theorem and
$\sup_{x\in[0,1]}px^{p-1}=p$ give
$|u^p-v^p|\le p|u-v|$.  These are the two stated cases.
\end{proof}

\begin{theorem}[Exponent-product regret]
\label{thm:full}
Let
\[
\mu_t^{(p)}(a)=
\rho_t(a)^{p_\rho}q_t(a)^{p_q}-\lambda C_t(a).
\]
With $a_t^\star\in\arg\max_{a\in\cA_t}\mu_t^{(p)}(a)$, define
$\Reg_p(T)=\sum_{t=1}^T[\mu_t^{(p)}(a_t^\star)-\mu_t^{(p)}(a_t)]$.
Assume $s_{j,t}(a)\le1$ and that, simultaneously for every feasible route
$a\in\cA_t$,
\[
0\le\widetilde j_t(a)-j_t(a)
\le2\beta_j s_{j,t}(a),
\qquad j\in\{\rho,q\},
\]
and that the cost in the index is the cost defining regret.  If $a_t$
maximizes the optimistic exponent-product index over $\cA_t$ and
$a_t^\star$ maximizes $\mu_t^{(p)}$ over $\cA_t$, then
\[
\begin{aligned}
&\mu_t^{(p)}(a_t^\star)-\mu_t^{(p)}(a_t)\\
&\quad\le
L_\rho\left(2\beta_\rho s_{\rho,t}(a_t)\right)^{\kappa_\rho}\\
&\qquad+\rho_t(a_t)^{p_\rho}
L_q\left(2\beta_qs_{q,t}(a_t)\right)^{\kappa_q}.
\end{aligned}
\]
If additionally
$\sum_{t\in\mathcal I_j}s_{j,t}(a_t)^2\le2\Gamma_{j,T_j}$ for each head,
with
\[
\Gamma_{j,T_j}=
\log\frac{\det(V_{j,T+1})}{\det(V_{j,1})},
\]
where $V_{j,1}$ includes the route-complete offline warm start and
$V_{j,T+1}$ is the final state after the $T$ online rounds,
then
\[
\Reg_p(T)\le
\sum_{j\in\{\rho,q\}}
L_j(2\beta_j)^{\kappa_j}
T_j^{1-\kappa_j/2}(2\Gamma_{j,T_j})^{\kappa_j/2}.
\]
\end{theorem}

\begin{proof}
Define the optimistic index
\[
U_t(a)=
\widetilde\rho_t(a)^{p_\rho}
\widetilde q_t(a)^{p_q}-\lambda C_t(a).
\]
Optimism of both factors and monotonicity of positive powers imply
$U_t(a_t^\star)\ge\mu_t^{(p)}(a_t^\star)$, while selection gives
$U_t(a_t)\ge U_t(a_t^\star)$.  Therefore
\[
\mu_t^{(p)}(a_t^\star)-\mu_t^{(p)}(a_t)
\le U_t(a_t)-\mu_t^{(p)}(a_t).
\]
The cost terms cancel.  The product difference telescopes as
\[
\widetilde\rho^{p_\rho}\widetilde q^{p_q}
-\rho^{p_\rho}q^{p_q}
=
(\widetilde\rho^{p_\rho}-\rho^{p_\rho})\widetilde q^{p_q}
+\rho^{p_\rho}(\widetilde q^{p_q}-q^{p_q}).
\]
Because $\widetilde q^{p_q}\le1$, Lemma~\ref{lem:power} and the
confidence-width assumption give the stated instantaneous bound.  If support
is empty, $\rho=0$, so its $q$ term vanishes exactly.

The $\rho$ term is accumulated on all rounds.  The $q$ term is at most its
unweighted confidence term and is accumulated only on
$\mathcal I_q$.  For $0<\kappa_j\le1$, the power-mean/H\"older inequality
yields
\[
\sum_{t\in\mathcal I_j}s_{j,t}(a_t)^{\kappa_j}
\le
T_j^{1-\kappa_j/2}
\left(\sum_{t\in\mathcal I_j}s_{j,t}(a_t)^2\right)^{\kappa_j/2}.
\]
Substitution of the elliptical-potential bound
\citep{abbasi2011linear}
$\sum_{t\in\mathcal I_j}s_{j,t}(a_t)^2\le2\Gamma_{j,T_j}$ and summation over
both heads gives the result.  In the standard finite-dimensional setting,
$\beta_j^2\Gamma_{j,T_j}=o(T_j)$ makes each growing-subsequence term
sublinear; a finite observed subsequence contributes only a finite term.
\end{proof}

\textbf{Approximation terms.}
The preceding telescope is what permits the $q$ confidence event and potential
to be defined only on its nonempty-support subsequence.  If representation
misspecification or cost prediction introduces per-round optimistic-index
error $\epsilon_t$ or cost error $\delta_t$, the same argument adds
$2\sum_t\epsilon_t+\lambda\sum_t|\delta_t|$ under the corresponding
two-sided error convention.  The theorem is conditional on valid confidence
events.

\end{document}